\documentclass[journal]{IEEEtran}
\usepackage{bm}
\usepackage{biblatex}
\usepackage[english]{babel}
\usepackage{mathrsfs}
\usepackage{hyperref}
\hypersetup{
    colorlinks,
    citecolor=black,
    filecolor=black,
    linkcolor=black,
    urlcolor=black
}

\usepackage{booktabs}
\usepackage{quiver}
\usepackage[most]{tcolorbox}
\usepackage{xcolor}
\colorlet{shadecolor}{orange!15}
\usepackage{stmaryrd}
\usepackage{mathtools}
\usepackage{algorithm}
\usepackage{algpseudocode}
\usepackage{float}
\usepackage{latexsym,amsmath,amscd,amssymb,graphics,wasysym}
\usepackage{enumerate}
\usepackage{wrapfig}
\usepackage{graphicx}
\usepackage{framed}
\usepackage{url}
\usepackage{color}
\usepackage{amsthm}
\usepackage{cancel}
\usepackage[utf8]{inputenc}
\usepackage{enumitem}

\makeatletter
\def\widebreve#1{\mathop{\vbox{\m@th\ialign{##\crcr\noalign{\kern3\p@}%
      \brevefill\crcr\noalign{\kern3\p@\nointerlineskip}%
      $\hfil\displaystyle{#1}\hfil$\crcr}}}\limits}

\def\brevefill{$\m@th \setbox\z@\hbox{$\braceld$}%
  \bracelu\leaders\vrule \@height\ht\z@ \@depth\z@\hfill\braceru$}
\makeatletter

\newcommand{\norm}[1]{\left\lVert#1\right\rVert}

\newcommand{\tl}[1]{\widetilde{#1}}
\newcommand{\wh}[1]{\widehat{#1}}

\newcommand{\aaa}[1]{\left \langle#1\right\rangle}

\newcommand{\pp}[2]{\frac{\partial #1}{\partial #2}}

\newcommand{\dd}[2]{\frac{d #1}{d #2}}

\newcommand{\bx}{\boldsymbol{x}}

\newcommand{\bPhi}{\boldsymbol{\Phi}}

\newcommand{\bA}{\boldsymbol{A}}
\newcommand{\br}{\boldsymbol{r}}

\newcommand{\ba}{\boldsymbol{a}}

\newcommand{\bSig}{\boldsymbol{\Sigma}}

\newcommand{\bv}{\boldsymbol{v}}

\newcommand{\bgamma}{\boldsymbol{\gamma}}
\newcommand{\bZ}{\boldsymbol{Z}}

\newcommand{\bP}{\boldsymbol{P}}

\newcommand{\bmu}{\boldsymbol{\mu}}

\newcommand{\bp}{\boldsymbol{p}}

\newcommand{\brho}{\boldsymbol{\rho}}

\newcommand{\bD}{\boldsymbol{D}}

\newcommand{\btau}{\boldsymbol{\tau}}

\newcommand{\btheta}{\boldsymbol{\theta}}

\newcommand{\bzero}{\boldsymbol{0}}

\newcommand{\bff}{\boldsymbol{f}}

\newcommand{\bsigma}{\boldsymbol{\sigma}}

\newcommand{\om}{\omega}

\newcommand{\mbA}{\mathbb{A}}

\newcommand{\mbM}{\mathbb{M}}

\newcommand{\mbR}{\mathbb{R}}
\newcommand{\mbB}{\mathbb{B}}

\newcommand{\mbK}{\mathbb{K}}

\newcommand{\mbI}{\mathbb{I}}
\newcommand{\mbJ}{\mathbb{J}}

\newcommand{\mbO}{\mathbb{O}}
\newcommand{\mbE}{\mathbb{E}}

\newcommand{\mcD}{\mathcal{D}}
\newcommand{\mcM}{\mathcal{M}}

\newcommand{\mcK}{\mathcal{K}}

\newcommand{\mcA}{\mathcal{A}}
\newcommand{\mcZ}{\mathcal{Z}}
\newcommand{\mcY}{\mathcal{Y}}
\newcommand{\mcR}{\mathcal{R}}
\newcommand{\mcF}{\mathcal{F}}

\newcommand{\mcW}{\mathcal{W}}

\newcommand{\mcE}{\mathcal{E}}
\newcommand{\mcQ}{\mathcal{Q}}
\newcommand{\mcC}{\mathcal{C}}

\newcommand{\mcH}{\mathcal{H}}
\newcommand{\mcV}{\mathcal{V}}

\newtheorem{theorem}{Theorem} 

\newtheorem{lemma}{Lemma}
\newtheorem{remark}{Remark}

\newtheorem{defn}{Definition}

\newcommand{\rem}[1]{}

\newcommand{\Ad}{\boldsymbol{Ad}}
\newcommand{\ad}{\boldsymbol{ad}}

\newcommand{\mse}{\mathfrak{se}}

\usepackage[utf8]{inputenc}

\usepackage{enumitem}
\setlist{
  topsep=2pt,
  itemsep=0pt,
  parsep=0pt,
  partopsep=0pt,
  leftmargin=*
}

\begin{document}
\pagenumbering{gobble}
\title{\vspace{0.16in}%
Gait Synthesis for Bioinspired Soft Slender Robotic Locomotion}

%\title{Slender Soft Robots in Locomotion: \\ A Cosserat-Lagrange-Poincar\'e Perspective}
% \author{Vaughn Gzenda, Robin Chhabra, \IEEEmembership{Senior Member, IEEE}}
\author{
Vaughn~Gzenda and
Robin~Chhabra,~\IEEEmembership{Senior Member, IEEE}%
\thanks{V. Gzenda and R. Chhabra are with the Department
of Mechanical, Industrial, and Mechatronics Engineering,
Toronto Metropolitan University, Toronto, ON, Canada
(e-mail: vaughn.gzenda@torontomu.ca; robin.chhabra@torontomu.ca).}%
}

\maketitle

\begin{abstract}
Soft slender mobile robots locomote through distributed body deformation and interaction with environment, yet conventional rod formulations do not explicitly relate these deformations to the resulting whole-body rigid motion.
We develop a planar Lagrange--Poincar\'e--Cosserat
(LPC) formulation that separates locked rigid
motion from internal deformation and reconstructs
a locomotion-oriented pose on $SE(2)$.
Using this representation, we formulate constrained
gait synthesis over periodic tendon-tension inputs
and employ a novel Cross-Entropy Method (CEM) with persistent
feasible memory. Forward and turning gaits are
demonstrated on a four-section tendon-driven rod, and the optimization method is
evaluated against standard, feasibility-first
CEM, and Covariance Matrix Adaptation.

\end{abstract}

% \begin{IEEEkeywords}
%     Soft robotics, locomotion, geometric mechanics,  Cosserat rod theory
% \end{IEEEkeywords}

% ==============================
% Introduction
% ==============================
\section{Introduction}

% motivation the approach: Why do we care about SSMRs? 
% add the fact: these robots can perform these tasks, if the robot wants to do a task in cluttered envisonment, must adapt the gait, must perform gait synthesis
% finding a gait synthesis method

% Soft Slender Mobile Robots (SSMRs) generate locomotion through distributed elastic deformations that produce net rigid displacement through environmental interaction forces \cite{chen2020soft,gamus2020understanding}. For terrestrial crawling robots, anisotropic friction forces convert periodic internal deformations into net translations and rotations \cite{darbois2018optimal,tirado2025multimodal}. From a control perspective, the resulting problem is to synchronize distributed actuation ensure that the deformable body produces a desired net rigid displacement while respecting its actuator constraints. This problem is challenging due to both actuation and environmental forces are distributed along the body and the relationship between deformation and whole body locomotion is generally nonlinear and configuration dependent.

Soft Slender Mobile Robots (SSMRs) can navigate confined and cluttered environments by utilizing distributed elastic deformations to generate locomotion \cite{chen2020soft,gamus2020understanding}. For terrestrial locomotion, anisotropic friction converts periodic body deformations into net translations and rotations \cite{darbois2018optimal,tirado2025multimodal}. Consequently, performing tasks such as forward locomotion and turning requires the synthesis of appropriate periodic actuation patterns. From a control perspective, the challenge is to coordinate distributed actuation to achieve a desired net rigid motion while satisfying actuator and deformation constraints. This is complicated by the nonlinear, configuration-dependent coupling between elastic deformation, distributed friction, and whole-body motion.

Model-based gait optimization provides one approach to this problem. Reduced-order models have been used to formulate tractable gait design problems for simple robotic crawlers, including a spring-mass-damper model \cite{shen2024optimal}, while optimization-based approaches have also been applied to kinematic continuum locomotion \cite{yang2025geometric}. Such models are attractive for control synthesis as they expose relatively few degrees of freedom and input variables. However, this reduction comes at the expense of distributed deformation and actuation commonly found in soft slender robots. Cosserat rod theory provides an alternative for modelling continuum deformation, tendon loading and distributed dynamics \cite{9272318,renda2024dynamics}. Strain-parameterization formulations provide finite-dimensional approximations suitable for simulation and control \cite{9272318}. Nevertheless, the Cosserat representation consists of a basepoint configuration together with an internal strain variable, while the motion of the basepoint does not provide an explicit measure of whole-body locomotion.

Geometric mechanics provides a complementary perspective in which locomotion is described by the coupling between internal shape changes and rigid motion \cite{branyan2017soft,yang2025geometric}. In classical locomotion models, this description provides a direct relationship between periodic shape trajectories and their resulting rigid displacement \cite{kelly1995geometric}. For Cosserat rods however, identifying an analogous rigid displacement is less direct as the states are continuously distributed.  
In the present work, we develop a rigid-flexible decomposition of planar rod dynamics that separates internal deformation from a locked rigid velocity and reconstructs a corresponding locked pose $g_{CM} \in SE(2)$. The locked configuration provides a control-oriented locomotion output from which forward displacement, lateral drift, heading change, and turning radius to be evaluated over a gait cycle.

% This configuration provides a control-oriented locomotion output from which the displacement over a gait cycle can be defined as $ \Delta g_{CM} = g_{CM}(t_k)^{-1} g_{CM}(t_{k+1})$ allowing forward displacement, lateral drift, heading change, and turning radius to be evaluated. 

Using this representation, gait generation is formulated as a constrained open-loop optimal control problem over a finite-dimensional family of periodic tendon inputs. The resulting optimization is nonlinear, simulation-based, and generally nonconvex, making sampling-based methods attractive. The Cross Entropy Method (CEM) provides a derivative-free framework for continuous optimization  \cite{de2005tutorial,kroese2006cross} and has been applied to robotic motion planning, model-predictive control and gait optimization \cite{bharadhwaj2020model,kobilarov2012cross,pinneri2021sample}. In the present problem, feasible long-horizon gaits can be sparse and may be lost when subsequent CEM generations contain few feasible samples. We therefore augment CEM with a persistent feasible-memory archive: previously certified feasible gait parameters remain eligible for future elite selection, while newly sampled candidates can replace them when they achieve low locomotion cost. 

% 

% ----------- old 
% This work's main contribution is a control-oriented framework for gait synthesis of tendon-driven planar SSMRs that combines continuum mechanics, geometric reductions, and constrained sampling based optimization. In particular, we: i) formulate a reduced planar Cosserat model in rigid-flexible coordinates and reconstruct the locked $SE(2)$ configuration as the locomotion output; ii) define cycle-level locomotion objectives and constraints based on the resulting rigid displacement; iii) formulate periodic tendon gait synthesis under anisotropic friction; and iv) introduce a feasible-memory CEM implementation that retains long-horizon feasible solutions while maintaining a number of distribution-update elites. 
% This framework is demonstrated through the synthesis of forward and turning gaits for a tendon-driven SSMR.

% ---- edit 
The main contribution of this letter is a control oriented formulation for gait synthesis of tendon-driven planar SSMRs that combines strain-parameterized Cosserat dynamics \cite{9272318} with Lagrange-Poincare reduction \cite{marsden1998symmetries,moghaddam2023singularity}, which has not been address in existing Cosserat rod formulations. Specifically, the formulation separates the rod's locked rigid velocity from its internal deformation dynamics and reconstructs an associated configuration on $SE(2)$. This provides a system-level locomotion output for evaluating net displacement, heading change, and turning performance without relying solely on the motion of a selected rod endpoint. Using this representation, we formulate constrained open-loop gait synthesis over finite-dimensional periodic tendon-tension profiles and employ a novel feasible-memory cross-entropy method to search for gaits satisfying long-horizon locomotion constraints. The resulting framework is demonstrated for forward and turning locomotion of a bending-dominated planar rod.

The planar rigid-flexible Cosserat dynamics is  presented in Section \ref{sec:planar-rigid-flexible-dynamics}, followed by gait synthesis in Section \ref{sec:gait-synthesis}, numerical results in Section \ref{sec:numerical-case-study}, and conclusions in Section \ref{sec:conclusion}.

% =======================================
% Rigid-Flexible Planar Cosserat Dynamics
% =======================================
\section{Planar Rigid-Flexible Cosserat Dynamics} \label{sec:planar-rigid-flexible-dynamics}

\subsection{Planar Soft Slender Mobile Robotic Kinematics}
The infinite-dimensional configuration space  $\mcQ = \{g(s) \in SE(2), \, | \, s\in [0,L]\}$ of a planar Cosserat rod is the space of all smooth curves embedded into the planar Special Euclidean group, $SE(2)$ describing nonlinear bending, extension/contraction and shearing.  Appendix~\ref{Appendix:rigid_motion_groups} summarizes the properties of $SE(2)$ and defines the associated maps and notation used throughout the paper.

Let $g(s)\in \mcQ$ be a Cosserat rod configuration, and let $g_{0}\coloneqq g(0)\in SE(2)$ denote the  pose of its basepoint. We define the internal/shape configuration $h(s)\coloneqq g_0^{-1}g(s)$ and the infinite-dimensional shape manifold $\mcQ_0 \coloneqq \{h(s)\in SE(2)\mid \ s\in [0,L],\, h(0) = \mbox{id}_{SE(2)}\}$, containing all such rod deformations. Thus, the configuration manifold decomposes as $\mcQ \cong SE(2) \times \mcQ_0$, and a rod motion $g(s,t) \in \mcQ$ separates into rigid and flexible factors:
\begin{align} \label{rigid-flexible-configuration}
    g(s,t) = g_{0}(t) h(s,t).
\end{align}  
The body-frame deformation field along the rod $\mcE_h \in \mse(2)^\vee$ is computed by taking a partial derivative of \eqref{rigid-flexible-configuration} in $s$, left multiplication of the result by $g^{-1}$ 
% The (material frame) deformation field admits the following relationship, defining the deformation field $\mcE_h$:
\begin{align}\label{locomotion_total_strain}
    \mcE_{g}\! := \!\left(g^{-1}\pp{g}{s} \right)^\vee \!\!\!= \left((g_{0} h)^{-1}g_{0} \pp{h}{s} \right)^\vee\!\!\! = \left(h^{-1}\pp{h}{s}\right)^\vee\!\!\! =: \mcE_{h}. 
\end{align} In components, $\mcE_h = (\kappa, \bgamma) \in \mse(2)^\vee = \mbR^3$ represents the bending, elongation, and shear deformations. The velocity of the basepoint is given by $\mcV_0 \in \mse(2)^\vee =\mbR^3$, and internal velocity deformation field $\mcV_h(s) \in \mse(2)^\vee = \mbR^{3}$, $s \in [0,L]$ satisfying the respective kinematic equations 
\begin{align}
    \dd{}{t}g_0 = g_0\wh\mcV_0, \quad \pp{}{t}h = h\wh\mcV_h. 
\end{align} Assuming $C^2$-continuity on $h(s,t)$, we find the compatibility equation between deformation and velocity fields 
\begin{align} \label{compatibility_equation}
    \pp{\mcV_h}{s} = \ad_{\mcV_h}\mcE_h + \pp{\mcE_h}{t}.
\end{align} Equation \eqref{compatibility_equation} is integrated with initial conditions $\mcV_h(0,t) = \bzero$ giving the geometric variational strain \cite{renda2020geometric}
\begin{align} \label{shape_GVS}
    \mcV_h = \Ad_{h^{-1}}\int^{s}_{0}\Ad_{h}\pp{\mcE_h}{t}d\sigma. 
\end{align} The total velocity field of the planar SSMR  \eqref{rigid-flexible-configuration} is 
\begin{align} \label{total_velocity_field}
    \mcV_g=\! \left(g^{-1}\pp{g}{t} \right)^\vee\!\!\!\! = \Ad_{h^{-1}}\mcV_0 + \mcV_h.
\end{align}

\subsection{Planar Lagrange-Poincare-Cosserat Theory}
Let $\mbM(s) \in \mbR^{3\times 3}$ be the mass matrix density for a planar Cosserat rod modelling the SSMR. 
\begin{defn}[Planar Cosserat Locked Inertia Tensor]
    Let $h(s) \in \mcQ_0$ be a shape configuration. We define the basepoint-frame planar Cosserat locked inertia tensor by
\begin{align} \label{locked_inertia}
    \mcM_0(h) := \int^{L}_{0}\Ad^\top_{h^{-1}(s)}\mbM(s)\Ad_{h^{-1}(s)}\, ds.
\end{align}
\end{defn} \noindent The term locked inertia stems from computing the system's total inertia while freezing the internal/shape configuration $h$, and may be interpreted as the inertia associated with the motion of the rod's center of mass. This mapping is independent of $g_0(t)$ and acts as an inertia tensor, relating the velocity of the center of mass to the total momentum of the system, both in the basepoint frame.

\begin{defn}[Cosserat Mechanical Connection] \label{normal_form_mechanical_connection}
    Given the Cosserat locked inertia and momentum map, we define the Cosserat mechanical connection $\mcA_B :T\mcQ \rightarrow \mse(2)^\vee$ by
\begin{align}
    \mcA_{B}(g_0,h,\mcV_0,\mcV_h) = \mcV_0 + \mcA(h,\mcV_h),
\end{align} where the local Cosserat mechanical connection is
\begin{align}\label{mechanical_connection_rigid_flexible}
    \mcA(h,\mcV_{h}) = \mcM_{0}^{-1}\int^{L}_{0}\Ad_{h^{-1}}^\top\mbM\mcV_hds.
\end{align} 
\end{defn} \noindent For a given shape $h(s)$, the connection $\mcA_B$ determines the absolute velocity of the locked system corresponding to $(\mcV_0,\mcV_h)$, expressed in the basepoint frame. In contrast to the finite-dimensional case \cite{moghaddam2023singularity}, the connection is parameterized by the continuous backbone variable $s\in [0,L]$ and is defined through an integral over the rod.

The connection $\mcA_B$ defines the absolute velocity $\mcW_0$  of the locked system, in the basepoint frame, i.e., 
\begin{align} \label{locked_inertia_velocity}
    \mcW_0 = \mcV_0 + \mcA(h,\mcV_h).
\end{align}

As a result of the Cosserat mechanical connection \eqref{mechanical_connection_rigid_flexible}, the configuration of the locked inertia (i.e., the centre of mass)  $g_{CM} \in SE(2)$ satisfies kinematic reconstruction equations described in the following Theorem.
\begin{theorem}[Kinematics of Locked Inertia]\label{prop_kinematic_locked_inertia}
    The pose of the locked inertia  $g_{CM} \in SE(2)$ evolves according to
    \begin{align} \label{locked_inertia_kinematics:eq1}
        & \dd{}{t}g_{CM} = g_{CM} \left(\Ad_{g_{CM}^{-1}g_0} \mcW_0\right)^{\wedge},\\ \label{locked_inertia_kinematics:eq2}
        & \dd{}{t}g_0 = g_0 \left(\mcW_0 - \mcA(h,\mcV_h) \right)^{\wedge}, 
    \end{align} subject to the initial conditions $g_0(0) = g(0,0)$ and  $g_{CM}(0)=\begin{bmatrix}
        \mbI_{2\times 2} & \br_{CM,0}\\ \bzero & 1
    \end{bmatrix}$, where $\br_{CM,0} = \frac{1}{M}\int^{L}_{0}\rho(s)\br(s,0) ds$ is the initial configuration of the rod's center of mass defined in terms of the mass density $\rho(s)$ and total mass $M = \int^{L}_0\rho(s)ds$. 
\end{theorem}
\begin{proof}
    The kinematics of the locked inertia satisfy $\dot g_{CM} = g_{CM}\wh{\mcW_{CM}}$. As the velocity of the locked inertia $\mcW_0$ is written in the basepoint frame, we find $\mcW_{CM} = \Ad_{g^{-1}_{CM}g_{0}}\mcW_0$. 
\end{proof}

\subsection{Discrete LPC Dynamics}
 We therefore obtain a finite-dimensional approximation of the Cosserat system by separating the spatial and temporal dependence of the strain field. Specifically, the strain is parameterized as
\begin{align}\label{finite_strain}
\mcE_h(s,t)=\bPhi(s)\btheta(t)+\mcE^{*}(s),
\end{align}
where $\bPhi(s)\in\mathbb{R}^{3\times3N_e}$ is a matrix of spatial basis functions for $N_e$ spatial elements, $\btheta(t)\in\mathbb{R}^{3N_e}$ is the corresponding vector of generalized strain coordinates, and $\mcE^{*}(s)\in\mse(2)^\vee\cong\mathbb{R}^{3}$ denotes the rest strain field. 
% Consequently, the compatibility equation induces a corresponding finite-dimensional parameterization of the velocity field $\mcV_h(s,t)$. 

The rod backbone is partitioned into $N_e$ finite elements of uniform length $\Delta s=L/N_e$, with nodal locations
$
0=L_0<\cdots<L_{N_e}=L,
$
where the $K^{th}$ element occupies the interval $[L_{K-1},L_K]$. Within each element, the configuration is reconstructed from the strain field using the kinematic relation \eqref{locomotion_total_strain}. Specifically, for any $s\in[L_{K-1},L_K]$, the rod configuration $g(s,t) = g_0(t) h(s,t)$ is approximated by
\begin{align} \notag
h(s,t)\approx
&\left(\prod_{i=1}^{K-1}
\exp\left(\wh{\mcE_h}(L_{i},t)\Delta s\right)\right) \\ \label{h_discretization}
&~~~~~~~~\exp\left(\wh{\mcE_h}(L_{K-1},t)(s-L_{K-1})\right).
\end{align}

Consequently, substituting \eqref{finite_strain} into  \eqref{shape_GVS} induces a finite-dimensional parameterization of the velocity field, we obtain the flexible Jacobian mapping $\mcV_h = \mbJ_{\theta}\dot{\btheta}$ by 
\begin{align} \label{flexible_jacobian}
    \mbJ_{\theta} := \Ad_{h^{-1}}\int^{s}_{0}\Ad_{h}\bPhi d\sigma\in \mbR^{3\times 3N_e}. 
\end{align}

Furthermore, it follows from \eqref{total_velocity_field} that the total velocity field is approximated by $\mcV_g \approx \mbJ_0\mcV_0 + \mbJ_\theta \dot\btheta$, with the rigid Jacobian  
\begin{align} \label{rigid_jacobians}
    \mbJ_0 := \Ad_{h^{-1}}.
\end{align} 

Using the flexible Jacobian \eqref{flexible_jacobian}, the discrete Cosserat mechanical connection $\mcA(\btheta) \in \mbR^{3\times 3N_e}$ under the strain parameterization is defined by
\begin{align} \label{discrete_mechanical_connection}
    \mcA(\btheta) :=\mcM_{0}^{-1}\int^{L}_{0}\!\!\!\!\!\Ad_{h^{-1}}^{*}\mbM\Ad_{h^{-1}}\!\!\int^{s}_{0}\!\!\!\Ad_{h}\bPhi d\sigma ds
\end{align}  
The mechanical connection introduces a change of velocity coordinates that eliminates the rigid–flexible cross terms in the kinetic-energy metric. Consequently, the equations of motion admit a block-diagonal inertia matrix in the locked rigid velocity and internal strain velocities, while retaining their configuration-dependent dynamical coupling. Together with the finite-dimensional strain parameterization, this structure provides a control-oriented representation for gait synthesis and rigid-motion reconstruction.

\begin{lemma}[Kinetic Energy Metric Diagonalization] \label{lemma_kinetic_energy} 
Using the change of variable in velocity coordinates $\mcV_g\mapsto(\mcW_0,\dot{\btheta})$ according to \eqref{total_velocity_field}  and \eqref{locked_inertia_velocity}, the kinetic energy is diagonalized 
\begin{align} 
    &K(\btheta,\mcW_0\dot\btheta) = \frac{1}{2}\aaa{\mcM_0\mcW_0,\mcW_0 } + \frac{1}{2}\aaa{\bar\mcM_\theta \dot\btheta, \dot\btheta} \\ 
    & \bar\mcM_\theta = \int^{L}_{0}\mbJ_{\theta}^\top\mbM\mbJ_{\theta}ds -\mcA(\btheta)^\top\mcM_0\mcA(\btheta). \label{mechanical_kinetic_energy}
\end{align}
\end{lemma}
\begin{proof}
    Follows from substitution of \eqref{total_velocity_field}, \eqref{locked_inertia_velocity} and \eqref{discrete_mechanical_connection} into the kinetic energy $K = \frac{1}{2}\int^{L}_{0}\aaa{\mbM\mcV_g, \mcV_g}ds$.
\end{proof} The discrete elastic potential energy is computed as 
\begin{align} \notag
    U = \frac{1}{2}\int^{L}_{0}\!\!\!\!\aaa{\mbK(\mcE_h - \mcE^{*}),\mcE_h - \mcE^{*}}ds = \frac{1}{2}\int^{L}_{0}\!\!\!\aaa{\bPhi^\top\mbK\bPhi\btheta, \btheta}ds
\end{align} where $\mbK \in \mbR^{3\times 3}$ is the stiffness matrix, and $\mcE^{*}(s)$ is the rest deformation. The Lagrangian of the planar Cosserat rod is the difference of kinetic and potential energies 
\begin{align} \label{lagrangian_eq}
    \ell =  K(\btheta,\mcW_0,&\dot\btheta) - U(\btheta)
\end{align} 

\begin{theorem}[Discrete LPC Equations]\label{thm_discrete_lagrange_poincare_equations}
    Let $(\mcF_{ext},\bSig_{ext})$ be external force and stress field, and  $(\mcF_-, \mcF_+)$ be boundary forces at the base and tip, respectively. Then, the discretized LPC equations are 
    \begin{align} \label{discrete_rigid_flexible_eqs}
        \begin{bmatrix}
            \mcM_{0}(\btheta) & \mbO_{3\times 3N_e} \\
            \mbO_{3N_e \times 3} & \bar{\mcM}_{\theta}(\btheta)
        \end{bmatrix}\begin{bmatrix}
            \dot{\mcW}_{0}\\ \ddot{\btheta}
        \end{bmatrix} + \left(\mcC + \mcD + \mcH\right)\begin{bmatrix}
            \mcW_{0}\\ \dot{\btheta}
        \end{bmatrix} = \begin{bmatrix}
            \bar\mcF_{0} \\ \bar\mcF_{\theta}
        \end{bmatrix},
    \end{align} where the mass matrices are given by \eqref{locked_inertia} and \eqref{h_discretization}, the Coriolis matrix $\mcC(\btheta,\dot{\btheta},\mcW_0) = \mbox{diag}(\Gamma,\bar\mcC_\theta)$ is constructed from $\bar \mcC_\theta = \mcC_\theta + \tl{\mcC}_\theta$ and
    \begin{align} \label{discrete_rigidflex_coriolismatrix:eq1}
     &\Gamma \coloneqq \frac{1}{2}\dot{\mcM}_0 - \tl\ad_{\mcM_0\mcW_0}\\
        & \mcC_{\theta} =  \int^{L}_{0}\mbJ^\top_\theta(s) \left(\mbM(s) \dot{\mbJ}_\theta - \ad_{\mbJ_\theta\dot{\btheta}}\mbM(s)\mbJ_\theta \right)\, ds,\\ \label{discrete_rigidflex_coriolismatrix:eq2}
        & \tl \mcC_\theta = -\dot{\bar{\mcM}}_{\theta} + \mbA(\btheta,\dot{\btheta})^\top\mcM_0\mcA + \frac{1}{2}\mbE(\btheta,\mcA\dot{\btheta})^\top\mcA.
    \end{align}  
    where the matrix $\mbA(\btheta,\dot{\btheta}) \in \mbR^{3\times 3N_e}$ is given by 
    \begin{align}\notag
        &\mcM_0\,\mbA = \int^{L}_{0}\!\!\!\!\Ad_{h^{-1}}^\top\dot{\mbJ}ds+ \int^{L}_{0}\!\!\!\!\Ad_{h^{-1}}^\top\mbM\ad_{\mcV_h - \Ad_{h^{-1}}\mcA\dot{\btheta}}\,\mbJ_{\theta}ds\\ \label{mech_conn_variation_mbA}
        &\quad \quad \quad \quad - \int^{L}_{0}\!\!\!\!\Ad_{h^{-1}}^\top\mbM\tl\ad_{\mcV_h - \Ad_{h^{-1}}\mcA\dot{\btheta}}\,\mbJ_{\theta}ds,
    \end{align} and the matrix $\mbE(\btheta,\mcY) \in \mbR^{3\times 3N_e}$ with $\mcY \in \mse(2)^\vee$ is
    \begin{align} \label{mech_conn_variation_mbE}
        \!\!\mbE(\btheta,\mcY)\! =\! \int^{L}_{0}\!\!\!\!\!\Ad_{h^{-1}}^\top\!\!\left(\!\mbM\ad_{\Ad_{h^{-1}}\mcY}\! -\! \tl\ad_{\mbM\Ad_{h^{-1}}\mcY} \right)\mbJ_\theta ds.
    \end{align}
    The wrenches $\bar{\mcF}_0$ and $\bar{\mcF}_\theta$ are defined by 
    \begin{align} \label{discrete_rigidflex_forces:eq1}
        &\bar\mcF_0 = \int^{L}_{0}\Ad_{h^{-1}}^\top\mcF_{ext}ds + \mcF_{-} + \Ad_{h^{-1}(L)}^\top\mcF_{+},\\ \label{discrete_rigidflex_forces:eq2}
        & \bar\mcF_{\theta} = \int^{L}_{0}\mbJ_{\theta}^\top\mcF_{ext}ds  + \mbJ_{\theta}^\top\mcF_{+} - \mcA^\top\bar\mcF_0 + \mcF_{int},\\
        & \mcF_{int} = -\mcK\btheta - \mcR\dot{\btheta}+ \int^{L}_{0}\bPhi^T(s)\bSig_{a}(\mcE_h,\btau) ds
    \end{align} with the remaining terms defined as follows:
    \begin{itemize}
    \item The rigid Coriolis coupling matrix $\mcH$ is given by
    \begin{align}
        &\mcH(\btheta,\mcW_0) = \begin{bmatrix}
            \mbO & \tl\ad_{\mcM_0\mcW_0}\mcA \\ \mcA^\top\tl\ad_{\mcM_0\mcW_0} &\mbB(\btheta,\mcW_0) 
        \end{bmatrix},
    \end{align} where the discretized curvature of  \eqref{discrete_mechanical_connection} is 
    \begin{align} \notag
        &\mbB(\btheta,\mcW_0) = \int^{L}_{0}\!\!\mbJ_\theta^\top \mbM\ad_{\Ad_{h^{-1}}\mcW_0}\mbJ_\theta ds  - \mcA^\top \tl\ad_{\mcM_0\mcW_0}\mcA\\ \notag
        &+  \int^{L}_{0}\Ad_{h^{-1}}^\top\left(\tl\ad_{\mbM \Ad_{h^{-1}}\mcW_0}  - \mbM \ad_{\Ad_{h^{-1}}\mcW_0}\right) \mbJ_\theta ds\\ \notag
        &-\int^{L}_{0}\mbJ_\theta^\top \tl\ad_{\mbM\Ad_{h^{-1}}\mcW_0}\left(\mbJ_\theta - \Ad_{h^{-1}}\mcA \right)ds\\  \label{discrete_curvature}
        &-\int^{L}_{0}\mbJ_\theta^\top \ad_{\Ad_{h^{-1}}\mcW_0}^\top\mbM\left(\mbJ_\theta - \Ad_{h^{-1}}\mcA \right)ds. 
    \end{align} 
    \item The curvature matrix $\mcD$ is given by  
    \begin{align}
        \mcD(\btheta,\mcW_0) = \begin{bmatrix}
            \mbO_{3\times 3} & \frac{1}{2}\mbE(\btheta,\mcW_0)\\ -\frac{1}{2}\mbE(\btheta,\mcW_0) &  \mbO_{3\times 3N_e}
        \end{bmatrix}.
    \end{align} 
    \end{itemize}
\end{theorem}

\begin{proof}
    It follows from Hamilton's variational principle applied to the discrete Lagrangian \eqref{lagrangian_eq} subject to external forces and boundary conditions. 
\end{proof}

\subsection{External Forces}
\paragraph{Contact} The crawling contact forces acting on planar SSMRs are modelled by anisotropic Coulomb friction ellipse
\begin{align} \label{friction_coulomb}
    \mcF_{f} = N\bmu\,\bp, \quad \bmu = \mbox{diag}(\mu_{\parallel},\mu_\perp), \quad \norm{\bp}\le1
\end{align} where $N$ is the normal force, $\mu_\parallel(s), \mu_\perp(s)$ are friction coefficients, and $\bp(s,t)$ is a normalized variable describing the stick/slip Coulomb forces. Sticking occurs when contact velocities $\bv_{contact} = \bzero$ and $\mcF_{f}^\top\bmu^{-2}\mcF_{fric} \le N^2$, while slipping occurs when the contact  $\bv_{contact} \ne 0$ and $\norm{\bp} = 1$ providing slip forces $\mcF_{f} = -N\bmu^2\bv_{contact}/\norm{\bmu \bv_{contact}}$.

For the purposes of efficient computation of Monte Carlo simulations, the Coulomb friction cone forces \eqref{friction_coulomb} are approximated by dissipative friction forces $\mcF_{f,diss} = -\pp{\mcR}{\bv_{contact}}$ defined by Rayleigh dissipation function 
\begin{align} \label{friction_smooth}
    \mcR(\bv_{contact}) = N\mu_{\parallel}\left(\sqrt{\norm{\bar\bmu \bv_{contact}}^2 + v_s^2} - v_s\right)
\end{align} where $\bar \bmu = \mbox{diag}(1,\mu_{\perp}/\mu_{\parallel})$, and smoothing parameter $v_s \ll 1$. 

\paragraph{Actuation} The actuation of the SSMR is modelled by adapting the tendon/fluidic chambers model \cite{renda2020geometric}.
Let $\br_{i}(s) = \br(s) + R(s)\bD_{i}$ be the location of the $i^{th}$ actuator at $s \in [0,L]$ with $g(s) = (R(s),\br(s)) \in \mcQ$ and the location of the centre line $\bD_{i}(s)$ at each cross section. It follows that the director $\partial_{s}\br_{i}$ in the body frame satisfies $\brho_{i} = R^{T}\partial_{s}\br_{i} = \bgamma + \wh{\kappa}\bD_{i} + \partial_{s}\bD_{i}$.
% \begin{align}
%     \brho_{i} = R^{T}\partial_{s}\br_{i} = \bgamma + \wh{\kappa}\bD_{i} + \partial_{s}\bD_{i}.
% \end{align} 
Modifying the construction in \cite{renda2020geometric}, we find the active stress due to $N_a$ actuators $\bSig_a(s,t)$ as 
\begin{align} \label{control_actuation}
    \bSig_{a}(\mcE_h,\btau)  =\! \sum^{N_a}_{i=1}\!\frac{1}{\norm{\brho_i}}\!\begin{bmatrix}
        -\bD_i^\top J \brho_i \\ \brho_i
    \end{bmatrix}\tau_i =: \mbB(\mcE_h)\btau. 
\end{align} 
% ==============================
% Gait Optimization 
% ==============================

\section{Gait Synthesis} \label{sec:gait-synthesis}
Locomotion is generated through periodic tendon actuation that induces internal shape deformations producing net rigid displacement through environmental contact. For a gait period $T$, the displacement of the locked configuration is $\Delta g_{CM} = g_{CM}(t)^{-1}g_{CM}(t+T) \in SE(2)$. The cycle-equivalent locked frame twist $\bar \mcW_{CM} \in \mse(2)^\vee$ over a gait cycle $[t, t+T]$ is  
\begin{align} \label{average_gait_velocity}
    \!\!\bar\mcW_{CM}\! =\! \frac{1}{T}\!\log_{SE(2)}^\vee\!\!\left(\Delta g_{CM}\right) \!=:\! \begin{bmatrix}
        \bar\om_{CM}, \bar v_{x,CM}, \bar v_{y,CM} 
    \end{bmatrix}\!\!^\top.
\end{align} By virtue of Theorem \ref{prop_kinematic_locked_inertia} the locked inertia configuration (orientation and centre of mass) is computed by time integration of the kinematic equations \eqref{locked_inertia_kinematics:eq1}-\eqref{locked_inertia_kinematics:eq2}.

Periodic motion of the internal shape is achieved through actuation forces $\btau$. The two tendons $\btau_i \in \mbR^2$ of each section $i$ are given in terms of differential tension $d_i$ by $\tau_{L,i} = \tau_0 + \frac{d_i}{2}$ and $\tau_{R,i} = \tau_0 - \frac{d_i}{2}.$
% \begin{align}
%     \tau_{L,i} = \tau_0 + \frac{d_i}{2}, \quad \tau_{R,i} = \tau_0 - \frac{d_i}{2}.
% \end{align} 
We prescribe periodic inputs to $d_i$ by 
\begin{align} \label{harmonic_inputs}
    d_i(t) = b_i + A_i\sin(\phi(t) + \phi_0 + \delta_i), 
\end{align} where the gait parameters are described by the force amplitude $A_i$, the differential bias $b_i$, the relative phase between sections $\delta_i$, the global phase offset $\phi_0$ and the global phase $\phi(t) = 2\pi f t$, where $f$ is the frequency. In practice, this actuation constraint is given by $A_i + |b_i| \le d_{max}$, and $\tau_i \le \tau_{max}$ for $ i=1,\dots,N_s$.  A two-harmonic extension was also investigated, but did not improve the optimized objective
under the tested computational budget.

% To avoid actuation saturation, we place a constraint $|d_i(t)| \le d_{max}$ on the maximum differential tendon tension. 

The gait-synthesis problem is formulated as a finite-dimensional, parameterized open-loop optimal control problem. The decision variables determine periodic differential tendon tensions, while the resulting state trajectories are obtained by integrating the nonlinear LPC dynamics \eqref{discrete_rigid_flexible_eqs} and reconstruction equations \eqref{locked_inertia_kinematics:eq1},\eqref{locked_inertia_kinematics:eq2}. Restricting the admissible control inputs to a sinusoidal family reduces the optimization dimension and provides interpretable amplitude, frequency, bias, and inter-section phase parameters. This restriction does not encompass arbitrary periodic inputs, and the resulting gaits do not provide feedback disturbance rejection or closed-loop stability guarantees.

Let $\ell \in \{\text{forward},\text{turn}\}$ be the locomotion task. Define the augmented state $\bx = (g_0,g_{CM},\btheta,\mcW_0,\dot\btheta)$, let $\bZ = (\bA, \boldsymbol{b}, \boldsymbol{\delta}, \phi_0)$ be the vectorized gait variables, and let $\btau(t) = \pi(t,\bZ)$ be the tendon inputs. The gait synthesis problem is formulated as the optimization problem of the form 
\begin{equation}\label{locomotion_problem}
\begin{aligned}
\min_{\bZ \in \mcZ}\quad & J_{\ell}(\bZ)\\
\text{subject to}\quad
& \dot{\bx} = \bff(\bx,\pi(t;\bZ)), \quad\bx(0) = \bx_0,\\
& c_{\ell,j}(\bx(\cdot;\bZ),\bZ)\leq 0,\,j=1,\ldots,n_{\ell,c}.
\end{aligned}
\end{equation} where $J(\bZ)$ is the locomotion cost function, $\bff$ is the dynamics \eqref{discrete_rigid_flexible_eqs} and kinematics \eqref{locked_inertia_kinematics:eq1}-\eqref{locked_inertia_kinematics:eq2}, $c_{\ell,j}$ are the constraints and $\mcZ$ is the set of admissible parameters.

Planar traversal of the SSMR requires both forward and turning locomotion. Forward locomotion progress is assessed by the cost of transport \cite{gabrielli1950price} of the centre of mass 
\begin{align}
    J_{\text{forward}}(\bZ) = \frac{W(\btau(\bZ))}{N\Delta x_{CM}} +   \lambda_{\om}\left(\frac{\om_{CM,rms}}{\om_{ref}} \right)^2
\end{align} where $N$ is the normal load, $W(\btau(\bZ))$ is the work incurred by the actuation model \eqref{control_actuation} under the gait $\bZ$; subject to constraints $c_{f,j}$ given by $\Delta x_{CM}/L \ge x^{forward}_{min},$ $|\Delta y_{CM}|/L \le y_{max}^{forward},$ and $|\Delta \theta_{CM}| \le \theta_{max}^{forward}$.

Given the average velocity of the centre of mass over a gait \eqref{average_gait_velocity}, we define the effective turning radius by 
\begin{align}
    % R = \frac{\sqrt{\bar v_{CM,x}^{2} + \bar v_{CM,y}^{2}}}{|\omega_{CM}|}.
        R = \sqrt{\bar v_{CM,x}^{2} + \bar v_{CM,y}^{2}}\Big/|\omega_{CM}|.
\end{align} Let $\mathcal{K}$ denote a set of scored cycles and $R_k$ is the associated turning radius of those cycles. The turning locomotion cost for Problem \ref{locomotion_problem} minimizes turning radius and work 
   \begin{align}
       J_{\text{turn}}(\bZ) =  \max_{k \in \mathcal{K}}\frac{R_{k}}{L} + \lambda_{W}W(\btau(\bZ))
   \end{align} subject to the constraints $c_{t,j}$ given by $\Delta x_{CM}/L \ge x^{turn}_{min}$, $|\Delta \theta_{CM}| \ge \theta_{min}^{turn}$, and $|\om_{CM}|>0$.

\begin{remark}
    We focus on left turning $(\Delta x_{CM},\Delta y_{CM},\Delta \theta_{CM})$ as right turning $(\Delta x_{CM},-\Delta y_{CM},-\Delta \theta_{CM})$ follows from the symmetry $(\bA,\boldsymbol{b},\boldsymbol{\delta},\phi_0) \mapsto (\bA,-\boldsymbol{b},\boldsymbol{\delta},\phi_0 + \pi) $.
\end{remark}

\subsection{Gait Optimization by Cross Entropy Method}
Solutions to the Locomotion Problem \eqref{locomotion_problem} are obtained by Monte Carlo simulations of the equations of motion \eqref{discrete_rigid_flexible_eqs} using the Cross Entropy Method (CEM) by modifying the approach given in \cite{pinneri2021sample} to promote sustainable long horizon  SSMR locomotion. 

Let $V_{\ell}(\bZ) = \sum_{j}\max(0, \frac{c_{\ell,j}(\bZ)}{\alpha_{\ell,j}})$ be a constraint feasibility measure, where $\alpha_{\ell,j}>0$ is characteristic scale the constraint. The constraints are feasible if $V_{\ell} = 0$ and infeasible if $V_{\ell} >0$, and let $\mathbf{F}$ denote the set of feasible trajectories. To prevent the loss of feasible solutions during the stochastic search, we introduce a persistent feasible-memory archive $\mathbf{M}$ of capacity $N_m$. Candidates satisfying the constraints over
the optimization horizon are admitted to the archive and ranked according to their objective values. At each generation, the archive is updated using the feasible candidates from the current population, retaining the best $N_m$ solutions. The archived candidates remain eligible for elite selection in subsequent generations, even when new populations contain few feasible solutions. Long-horizon feasibility is assessed separately by replaying the selected gait over an extended
validation horizon.

\begin{algorithm}
\caption{Feasible-Memory Cross-Entropy Method}
\label{alg:fm-cem}
\begin{algorithmic}[1]
\Require Initial mean $\bmu_0$, covariance $\bsigma_0$,
population $N_p$, elites $N_{\text{elite}}$, memory size $N_m$, and generations $N_g$
\State $\mathbf{M}_0 \gets \emptyset$
\For{$g=0,\ldots,N_{g}-1$}
    \State Sample
    $\bZ_i \sim
    \mathcal{N}(\bmu_g,\mathrm{diag}(\bsigma_g^2))$,
    $i=1,\ldots,N_p$
    \State Evaluate each $\bZ_i$ to obtain cost $J_{\ell,i}$
    and violation $V_{\ell,i}$
    \State $\mathbf{A}_g \gets
    \{(\bZ_i,J_{\ell,i},V_{\ell,i})\}_{i=1}^{N_p}$
    \State $\mathbf{F}_g \gets
    \{\ba\in\mathbf{A}_g \mid V_\ell(\ba)=0\}$
    \State Update feasible memory:
    \[
    \mathbf{M}_{g+1}
    \gets
    \operatorname{Top}_{N_m}
    \left(\mathbf{M}_g\cup\mathbf{F}_g\right)
    \]
    \State Form selection pool
    $\mathbf{P}_g\gets
    \mathbf{M}_{g+1}\cup\mathbf{A}_g$
    \State Rank $\mathbf{P}_g$ feasibility-first:
    feasible candidates by $J$, otherwise by $V$
    \State $\mathbf{E}_g\gets
    \operatorname{Top}_{N_{\text{elite}}}(\mathbf{P}_g)$
    \State Compute
    $\bar{\bZ}_{\text{elite}}=\operatorname{mean}(\mathbf{E}_g)$,
    $\bar\bsigma_{\text{elite}}=\operatorname{std}(\mathbf{E}_g)$
    \State Update
    \begin{align}
        &\bmu_{g+1} \notag
    =(1-\beta)\bmu_g+\beta\bar{\bZ}_{\text{elite}} \\ \notag
    &\bsigma_{g+1}
    =
    \max\!\left\{
    (1-\beta)\bsigma_g+\beta \bar\bsigma_{\text{elite}},\,
    \sigma_{\min}\mathbf{1}
    \right\}
    \end{align}
\EndFor
\State \Return best feasible candidate in $\mathbf{M}_G$
\end{algorithmic}
\end{algorithm}

% ==============================
% Numerical Studies
% ==============================
\section{Numerical Case Study} \label{sec:numerical-case-study}

\textbf{Simulation Set-up:} We demonstrate the proposed approach on a planar SSMR modelled as a Kirchhoff rod, representing bending-dominated deformation under the tendon-driven actuation \eqref{control_actuation} \cite{renda2020geometric}. The rod has length $L=1.0\,\mathrm{m}$, radius $r=0.01\,\mathrm{m}$,
Young's modulus $E=10^5\,\mathrm{Pa}$, Poisson's ratio $\nu=0.49$, and density $\rho=1000\,\mathrm{kg/m^3}$. Four sections are actuated by two tendons each. The anisotropic friction coefficients are $\mu_\parallel=0.0218$ and $\mu_\perp=10\mu_\parallel$. 

Gait synthesis uses the regularized friction
model \eqref{friction_smooth}, with $v_s=7.87\times10^{-6}\,\mathrm{m/s}$, and a semi-implicit integrator with time step $\Delta t=10^{-3}\,\mathrm{s}$. The selected gaits are subsequently evaluated under
nonsmooth Coulomb friction \eqref{friction_coulomb} using Moreau time stepping \cite{moreau1988unilateral}.

\begin{figure}[t]
    \centering
    \includegraphics[width=\columnwidth]{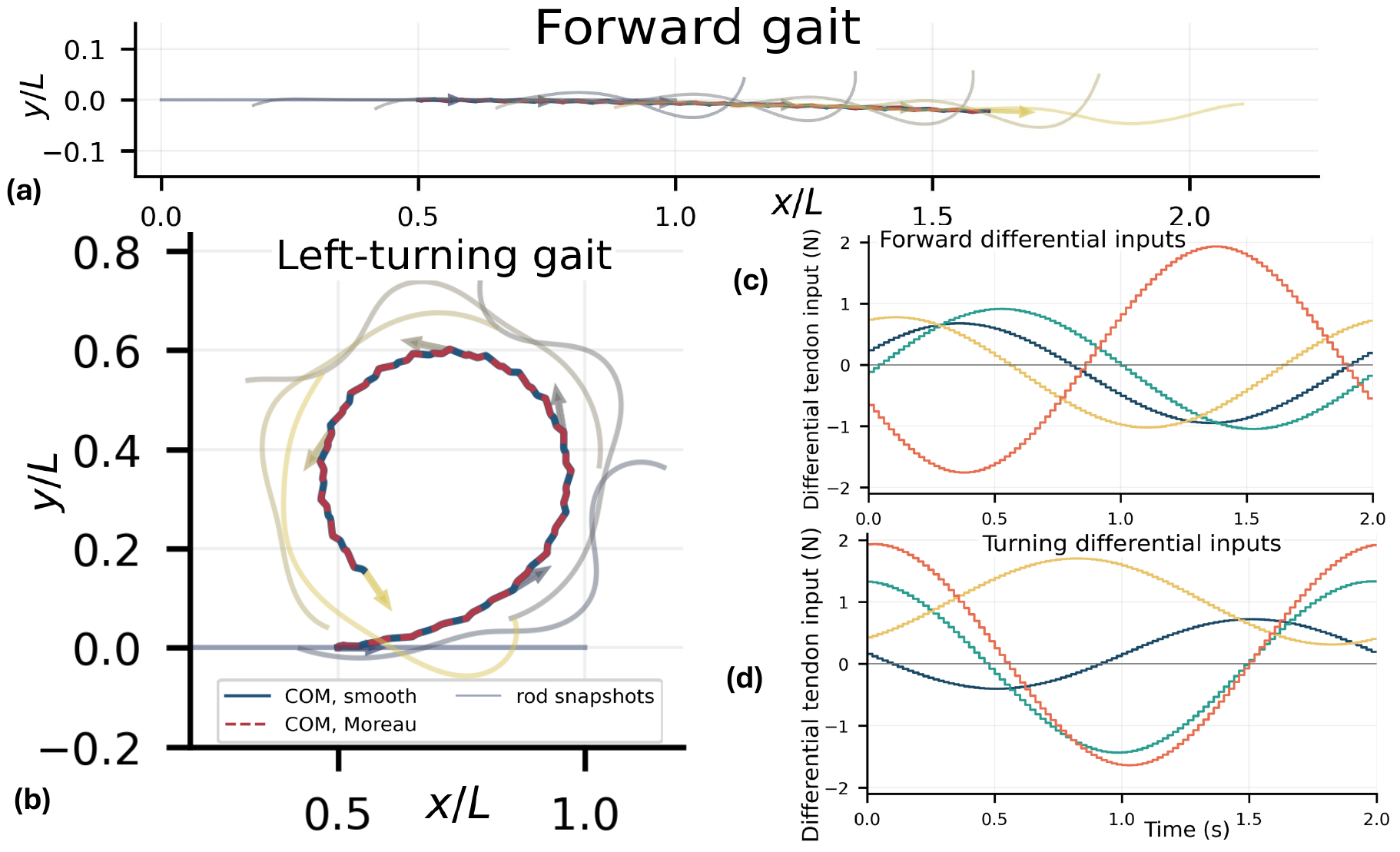}
    \caption{Optimized planar SSMR locomotion:
    (a) forward gait and centre-of-mass
    trajectory; (b) left-turning gait and
    centre-of-mass trajectory;
    (c) forward differential tendon inputs;
    (d) turning differential tendon inputs.}
    \label{fig:optimized_gaits}
\end{figure}

\textbf{Forward and Turning Locomotion:}
Figure~\ref{fig:optimized_gaits} illustrates the forward and left turning gaits, including the centre-of-mass trajectories, rod configuration, and differential tendon inputs over one actuation period. The forward gait achieves approximately $1.11 \, \mbox{m}$, of net displacement over $40\,\mathrm{s}$, with mean speed $0.0285\, \mbox{m/s}$, lateral drift $-2.19 \, \mbox{cm}$, and heading change of $-1.85^\circ$. The left-turning gait achieves an effective turning radius $R/L =0.257$ with angular velocity $0.145\, \mbox{rad/s}$. The differential tendon biases produce the asymmetry associated with the turning motion. For both gaits we find agreement between the components increments $\Delta g$ on the order of $10^{-5}$ for the smooth \eqref{friction_smooth} and nonsmooth \eqref{friction_coulomb} models.

% For both gaits we find close agreement between the components increments $\Delta g_{CM}$ for the smooth \eqref{friction_smooth} and nonsmooth \eqref{friction_coulomb} models.}

\begin{figure}[t]
    \centering
    \includegraphics[width=\columnwidth]{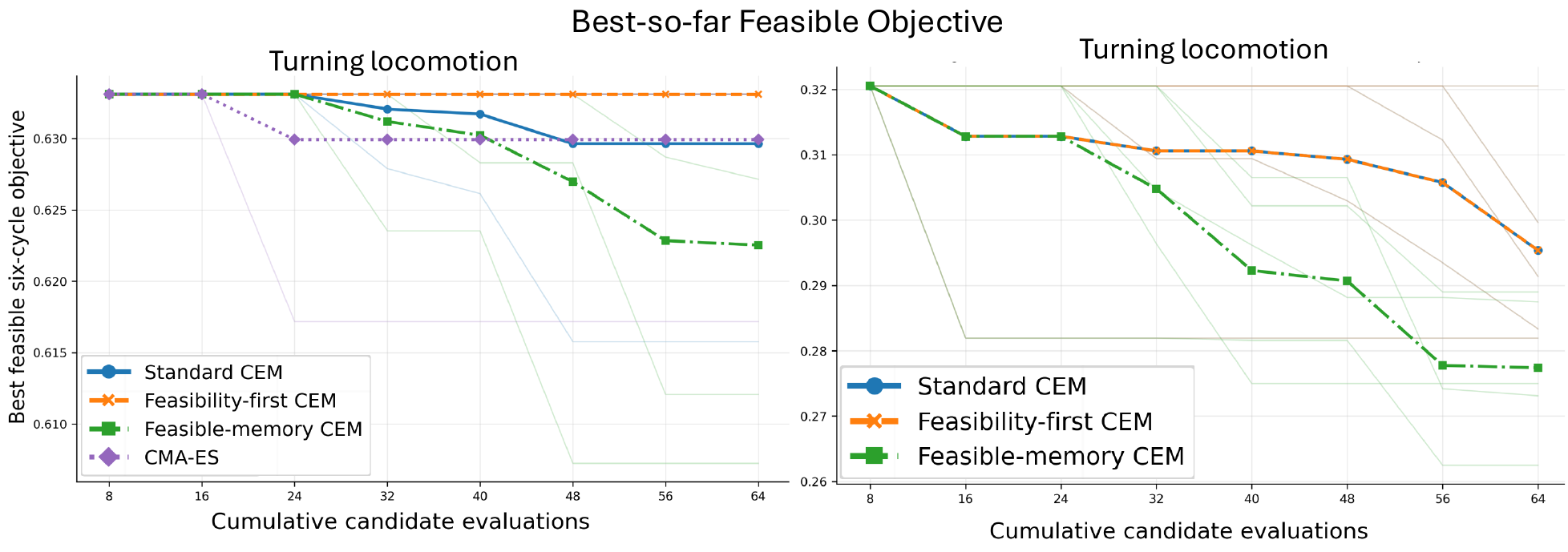}
    \caption{Best-so-far feasible objective versus CEM generation for standard CEM, feasibility-fist CEM and FM-CEM over five paired warm-start seeds. CMA-ES is also compared for the forward gait. The thick curves denote the mean and the lighter curves denote individual runs. Lower values indicate improved objective performance.}
    \label{fig:cem_ablation}
\end{figure}

\textbf{Ablation/Comparison Study:}
We compare standard CEM, feasibility ranked-first CEM,
Covariance Matrix Adaption (CMA-ES) \cite{hansen2001completely} and FM-CEM on the forward locomotion task using five paired warm-start seeds, with 64 candidate evaluations per run. Figure~\ref{fig:cem_ablation} shows the mean best-so-far feasible objective \cite{hansen2016perfass}. FM-CEM achieved a lower mean best-feasible objective ($0.6225$) than standard CEM ($0.6296$), feasibility-first CEM ($0.6331$), and fixed-penalty CMA-ES ($0.6299$).
Across 320 evaluations per method, FM-CEM
produced 69 feasible candidates, compared with
41, 24, and 9, respectively.
These results indicate improved feasible
sampling under the tested evaluation budget.
% FM-CEM achieves a final mean cost of $0.6225$, compared with $0.6296$,  $0.6331$ and  for standard, feasibility-first CEM, and CMS-ES respectively. It also produces 69 feasible candidate evaluations, compared with 41, 24, and 9
% respectively, out of 320 evaluations per method. All three methods satisfy the
% 20-cycle smooth-friction validation constraints in all five seeds. }

% $J_{\text{best},\ell}(k)=\min_{i\le j \le k,\bZ_j\in\mcF}J_\ell(\bZ_j)$ for $k$ candidates.

\textbf{Numerical Sensitivity Study:}
The optimized gaits were replayed under variations of the friction smoothing parameter $v_s$ and $\pm10\%$ perturbations of the friction coefficients,
without reoptimization. Within the smoothing range $v_s\in\{7\cdot 10^{-6},7\cdot 10^{-5}\}$, mean displacement varied by less than $1.1\times10^{-5}L$, with smaller values requiring smaller time steps. Under friction perturbations, all ten replays satisfied physical constraints, but task feasibility was retained in only three forward and one turning case, with the nominal turning gait itself task-infeasible. Increasing both friction coefficients by $10\%$ reduced forward displacement by $42.5\%$. Each 64-evaluation CEM run required a median of $28.9\,\mathrm{min}$, and CMA-ES required $38\,\mathrm{min}$ on an Apple M4 Mac mini. These results highlight the sensitivity of open-loop gait optimization to uncertain contact conditions.

\section{Conclusion}\label{sec:conclusion}
This letter presented a rigid--flexible formulation for planar SSMR locomotion and demonstrated its application to constrained gait synthesis. Numerical simulations produced forward and turning locomotion, while comparisons with conventional CEM and CMA-ES showed that FM-CEM improved feasible candidate discovery and achieved modest reductions in locomotion cost. The results also revealed sensitivity to the assumed friction coefficients. The present numerical study is limited to a bending-dominated rod model and a finite-dimensional family of periodic, open-loop tendon inputs. Future work will investigate robust gait synthesis, feedback control, and experimental validation on a physical tendon-driven SSMR.

\printbibliography

\appendices

\section{Planar Rigid Motion Groups} \label{Appendix:rigid_motion_groups}

The planar special Euclidean group is
$SE(2)=SO(2)\ltimes\mathbb R^2$, with
$g=(\Lambda,\br)$, $\Lambda\in SO(2)$,
and $\br\in\mathbb R^2$. We identify the Lie algebra
$\mse(2)\simeq\mathbb R^3$ through
$\mcV=(\omega,\bv)$ and
$\wh{\mcV}=
\begin{bmatrix}
\omega J & \bv\\
\bzero & 0
\end{bmatrix}$,
where
$J=\begin{bmatrix}0&-1\\1&0\end{bmatrix}$.
The adjoint and Lie algebra adjoint are
represented by
\begin{equation}
\Ad_g=
\begin{bmatrix}
1 & \bzero_{1\times2}\\
-J\br & \Lambda
\end{bmatrix},
\quad
\ad_{\mcV}=
\begin{bmatrix}
0 & \bzero_{1\times2}\\
-J\bv & \omega J
\end{bmatrix}.
\end{equation}
Let $\mse(2)^*$ be the dual Lie algebra of wrenches. For $\bP=(\tau,\boldsymbol f)\in\mse(2)^*$,
the coadjoint tilde operator, defined by

$\langle\ad_{\mcV}^\top\bP,\mcY\rangle
=\langle\bP,\ad_{\mcV}\mcY\rangle$ is
\begin{equation}
\tl\ad_{\bP}=
\begin{bmatrix}
0 & (J\boldsymbol f)^\top\\
-J\boldsymbol f & \bzero_{2\times2}
\end{bmatrix},
\end{equation}

\end{document}